\documentclass[]{spie}
\RequirePackage[T1]{fontenc}

\usepackage{amsmath,amsfonts,amssymb,booktabs,graphicx}
\usepackage{xurl}
\usepackage[hidelinks]{hyperref}
\graphicspath{{figures/}}
\title{Geometric quality assessment of 3D-printed concrete using structure from motion point clouds}
\author[a]{Honghui Du}
\author[a]{Binyao Guo}
\author[b]{Yushu Pan}
\affil[a]{Department of Civil, Environmental, and Geo-Engineering, University of Minnesota, Minneapolis, MN, USA}
\affil[b]{Department of Computer Science, Columbia University, New York, NY, USA}
\authorinfo{E-mail: du000211@umn.edu; guo00544@umn.edu; yp2602@columbia.edu}
\hypersetup{pdfauthor={Honghui Du, Binyao Guo, Yushu Pan},pdftitle={Geometric quality assessment of 3D-printed concrete using structure from motion point clouds}}
\begin{document}
\maketitle
\begin{abstract}
Assessing the geometric quality of 3D-printed concrete calls for a clear procedure to determine how well a printed component matches its intended design and where closer inspection is needed. A component can appear close to the design overall while containing regions with substantial deviations, so an average score alone gives an incomplete assessment. We present a point-cloud workflow that connects overall shape assessment with the location and extent of local deviations, providing guidance for geometric quality inspection of 3D-printed concrete. The workflow compares aligned point clouds reconstructed through structure from motion and multi-view stereo with a common CAD reference. It combines surface distances, differences in surface-normal orientation, and spatial maps to describe how much the printed shape differs from the design and where those differences occur. A case study of nine specimens shows that a smaller average distance does not necessarily indicate closer agreement throughout the component. Distance distributions identify specimens with larger local deviations, while the maps locate the affected regions. Reading these outputs together distinguishes broadly distributed shape differences from deviations concentrated in part of a specimen. The workflow supports comparison between printed components and helps direct further inspection toward regions that an overall score alone can obscure.
\end{abstract}
\keywords{3D concrete printing, point-cloud inspection, structure from motion, local deviations}

\section{Introduction}
\begin{figure}[!htb]
\centering
\includegraphics[width=.47\linewidth]{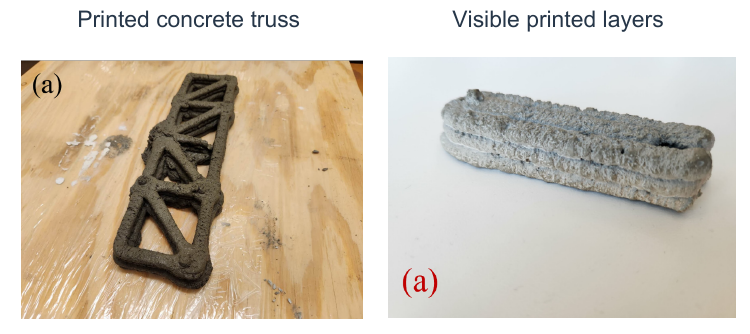}
\caption{Printed truss and beam layers from the source thesis~\cite{guo2023thesis}, Figs.~3.4(a) and 3.15(a). The photographs illustrate the printed forms.}
\label{fig:physical}
\end{figure}

Geometric quality assessment requires a procedure to compare printed concrete with its design~\cite{buswell2018,wolfs2024quality}. Fresh concrete can deform under its own weight and later layers despite a prescribed toolpath~\cite{perrot2016,wolfs2018}. Photographs and 3D measurements capture surface geometry~\cite{mawas2026review,otto2024quality,zaki2024monitoring,maboudi2025inspection}, but a small average distance from CAD can hide larger local deviations. Figure~\ref{fig:physical} shows examples from the source thesis~\cite{guo2023thesis}.

We present a workflow connecting overall shape assessment with the extent and location of local deviations. Mean distances summarise overall agreement, 95th percentiles describe larger deviations, and spatial maps locate them. Surface-normal angles add orientation information.

The source thesis examined overall shape, surface defects, and layer dimensions~\cite{guo2023thesis}. We develop its overall-shape assessment for nine G1 specimens sharing one CAD reference. We also assess sensitivity to CAD sampling using nearest-point and local-plane distances.

\section{Related work}
Standard test parts support comparison of manufacturing capability~\cite{buswell2022benchmark}. Geometric capture methods include multi-view RGB-D~\cite{zaki2024monitoring}, laser scanning, photogrammetry, and structured light~\cite{maboudi2025inspection}. Surface-quality assessment~\cite{otto2024quality} and broader inspection reviews~\cite{mawas2026review} distinguish measurement targets from capture systems. In-line laser profiles also provide layer dimensions, cross-sectional area, and texture~\cite{versteege2025geometry}. Our analysis uses completed reconstructions rather than an in-line sensor.

SfM estimates cameras and sparse points; MVS reconstructs a denser cloud~\cite{schonberger2016sfm,schoenberger2016mvs}. Registration methods include ICP~\cite{besl1992icp} and learned point matching~\cite{qin2022geotransformer}. We use the alignment from the source thesis.

M3C2 compares local neighbourhoods along normals with confidence intervals~\cite{lague2013m3c2}; SfM precision maps account for spatially varying reconstruction uncertainty~\cite{james2017precision}. Our single-neighbour plane distances do not include these uncertainty estimates. Fixed specimen clouds and varied CAD sampling isolate only reference-sampling effects. Learned anomaly methods use image-to-shape alignment~\cite{bhunia2024looking} or synthetic anomalies and reconstruction~\cite{li2024anomaly}. Without verified defect labels, our outputs describe geometric deviations rather than validated defect detection. Differentiable meshfree methods can simulate mechanical response when constitutive and loading information is available~\cite{du2024nim,du2026jaxmpm}.

\section{Data}
\subsection{Photographs, SfM, and dense point clouds}
We use aligned point clouds from the source thesis study~\cite{guo2023thesis}. Photographs used a Sony Alpha 6000 (24.3-megapixel APS-C sensor; 16--50\,mm f/3.5--5.6 lens), ground-level and elevated views, and at least 60\% overlap. The thesis reports 32 and 18 photographs for the truss and beam examples, respectively. Image counts for individual G1 specimens are unavailable.

\begin{figure}[!htb]
\begin{minipage}[t]{.56\linewidth}\vspace{0pt}
\centering
\includegraphics[width=\linewidth]{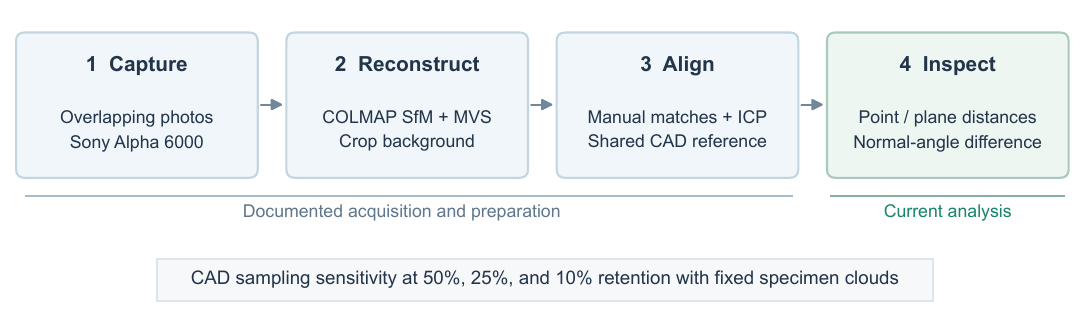}
\caption{Image-to-inspection workflow. The source thesis describes SfM/MVS reconstruction, manual initial matching, and ICP alignment. The inspection uses the resulting aligned point clouds.}
\label{fig:workflow}
\end{minipage}
\hfill
\begin{minipage}[t]{.40\linewidth}\vspace{0pt}
\centering
\includegraphics[width=\linewidth]{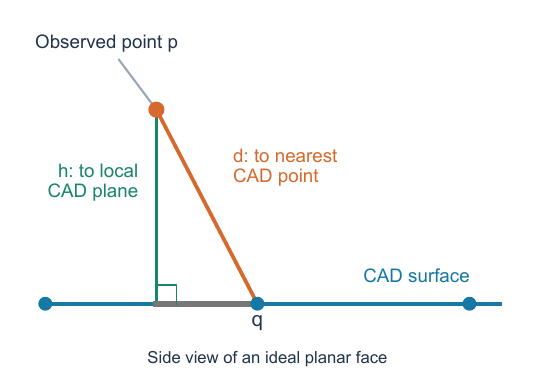}
\caption{Distances on an ideal planar face: $d$ is nearest-point distance and $h$ its perpendicular component. Blue dots are CAD samples; $p$ is observed and $q$ its nearest sample. Schematic, not measured data.}
\label{fig:metric}
\end{minipage}
\end{figure}

COLMAP provided SfM and dense MVS~\cite{schonberger2016sfm,schoenberger2016mvs}. Background removal and initial matching were manual, followed by CloudCompare ICP~\cite{guo2023thesis,cloudcompare}. Our analysis uses the aligned point clouds (Fig.~\ref{fig:workflow}).

\subsection{Nine specimens with one common reference}
The dataset includes all nine G1 specimens, which share one CAD reference. Inclusion was independent of the measured distances. Q1--Q3 are mix-design group labels with unverified recipes, and P identifies individual specimens (Table~\ref{tab:protocol}). Eight specimen clouds contain 100,000 points each and G1Q1P4 contains 58,170, for a total of 858,170 observed points. The CAD reference contains 100,016 points.

\begin{table}[!htb]
\setlength{\belowcaptionskip}{3pt}
\caption{Study data and sampling settings. Q denotes the mix-design group and P identifies individual specimens.}
\label{tab:protocol}
\centering\small
\begin{tabular}{@{}ll@{}}
\toprule
Item & Setting \\
\midrule
Q1 specimens & G1Q1P1, G1Q1P2, G1Q1P4 \\
Q2 specimens & G1Q2P1, G1Q2P2, G1Q2P3 \\
Q3 specimens & G1Q3P4, G1Q3P5, G1Q3P6 \\
Observed points & 858,170 across nine specimens \\
Shared CAD reference & 100,016 points \\
Reference retained & 100\%, 50\%, 25\%, 10\% \\
Random seeds & 17, 29, 43 \\
Group summaries & Equal weight per specimen \\
\bottomrule
\end{tabular}
\end{table}

\subsection{Scale and coordinate system}
Let $P=\{\mathbf p_i\}_{i=1}^{N}$ be a specimen point cloud and $Q=\{\mathbf q_j\}_{j=1}^{M}$ the CAD point cloud. We report distances as percentages of the CAD bounding-box diagonal,
\begin{equation}
L=\left\|\max_j\mathbf q_j-\min_j\mathbf q_j\right\|_2,
\end{equation}
The extrema are coordinate-wise. A distance of 1\% is $0.01L$ in the point-cloud coordinate system. The full-CAD value of $L$ is fixed throughout. Unverified physical scale and earlier alignment prevent interpreting these percentages as calibrated dimensional errors.

\section{Methods}
We compare all specimens with the full 100,016-point reference, then reduce CAD sampling while fixing specimen coordinates and $L$.
\begin{equation}
 j(i)=\arg\min_j\|\mathbf p_i-\mathbf q_j\|_2,\qquad
 d_i=\|\mathbf p_i-\mathbf q_{j(i)}\|_2.
\label{eq:point}
\end{equation}
The normalized distance is $\delta_i=100d_i/L$. We calculate the mean, median, and 95th percentile over every observed point. The mean describes overall separation from the sampled design; the 95th percentile is the distance below which 95\% of points fall.

Unsigned distances cover only reconstructed surfaces and do not distinguish inward from outward deviations. CAD-to-specimen distances help identify sparse or missing observations.

\subsection{Difference in surface orientation}
We also compare the surface orientation at each observed point with that at its nearest CAD point. Using the unit normals from the two clouds, we calculate
\begin{equation}
 \theta_i=\frac{180}{\pi}\arccos\!\left(
 \operatorname{clip}\bigl(|\widehat{\mathbf n}^{P}_i\cdot
 \widehat{\mathbf n}^{Q}_{j(i)}|,0,1\bigr)\right).
\end{equation}
Angles range from $0^\circ$ (parallel) to $90^\circ$ (perpendicular). The absolute dot product ignores normal sign. We normalise the supplied normals and compare only valid, nonzero pairs.

\subsection{Distance to a local CAD plane}
The same nearest CAD point and its CAD unit normal $\widehat{\mathbf n}_{j(i)}$ define a local plane. The perpendicular distance is
\begin{equation}
 h_i=\left|(\mathbf p_i-\mathbf q_{j(i)})^{\mathsf T}
 \widehat{\mathbf n}_{j(i)}\right|,\qquad
 \eta_i=100h_i/L.
\label{eq:plane}
\end{equation}
Nearest-point distance includes perpendicular and tangential separation (Fig.~\ref{fig:metric}). On a planar face,
\begin{equation}
 d_i^2=h_i^2+\|\mathbf t_i\|_2^2,
\label{eq:decomposition}
\end{equation}
where $\mathbf t_i$ is the tangential offset, which includes CAD sample spacing. Point-to-plane distance excludes this component.

A local plane may extend beyond a corner or miss curvature. Since $0\le h_i\le d_i$, its smaller distance does not establish greater accuracy.

\subsection{Sensitivity to CAD sampling}
An observed point on the intended surface can fall between CAD samples and have nonzero nearest-point distance. We retain 50\%, 25\%, or 10\% of CAD points without replacement (seeds 17, 29, 43). Each subset is shared by all specimens; specimen coordinates, alignment, and retained normals are fixed. This design yields 81 comparisons across nine specimens, three reduced sampling fractions, and three random seeds.

For each specimen and seed, we express the change relative to the mean distance obtained with the full CAD cloud:
\begin{equation}
 \Delta(f)=100\left(\frac{\bar d(f)}{\bar d(1)}-1\right),
\end{equation}
Here $f$ is the retained fraction; the same expression applies to $\bar h$. A 20\% increase is a score change, not specimen deformation. We average results across seeds for each specimen and report the mean and sample SD across nine specimens.

\subsection{Implementation}
We use SciPy spatial trees to match points from their PLY coordinates. We calculate distances directly from those matches using Eqs.~\eqref{eq:point} and~\eqref{eq:plane}.

\section{Results}
\subsection{Comparison with the full CAD reference}
Q2 has the largest mean nearest-point distance (Table~\ref{tab:results}); every Q2 specimen exceeds all Q1/Q3 specimens. Point-to-plane means follow the same order. Each group averages three specimen means; unverified recipes prevent attributing differences to material properties.

\begin{table}[!htb]
\setlength{\belowcaptionskip}{3pt}
\caption{Mean $\pm$ sample SD across three specimens per group. Distance values are \% of the common CAD diagonal.}
\label{tab:results}
\centering\small
\setlength{\tabcolsep}{3pt}
\begin{tabular}{@{}lccc@{}}
\toprule
Metric & Q1 & Q2 & Q3 \\
\midrule
Point-distance mean & $1.004\!\pm\!.142$ & $1.601\!\pm\!.148$ & $.857\!\pm\!.165$ \\
Point-distance 95th & $2.750\!\pm\!.251$ & $3.387\!\pm\!.293$ & $3.088\!\pm\!.942$ \\
Plane-distance mean & $.928\!\pm\!.147$ & $1.534\!\pm\!.160$ & $.784\!\pm\!.174$ \\
Normal angle ($^\circ$) & $26.73\!\pm\!1.82$ & $32.97\!\pm\!5.28$ & $27.53\!\pm\!1.64$ \\
\bottomrule
\end{tabular}
\end{table}

\begin{figure}[!htb]
\centering
\includegraphics[width=.85\linewidth]{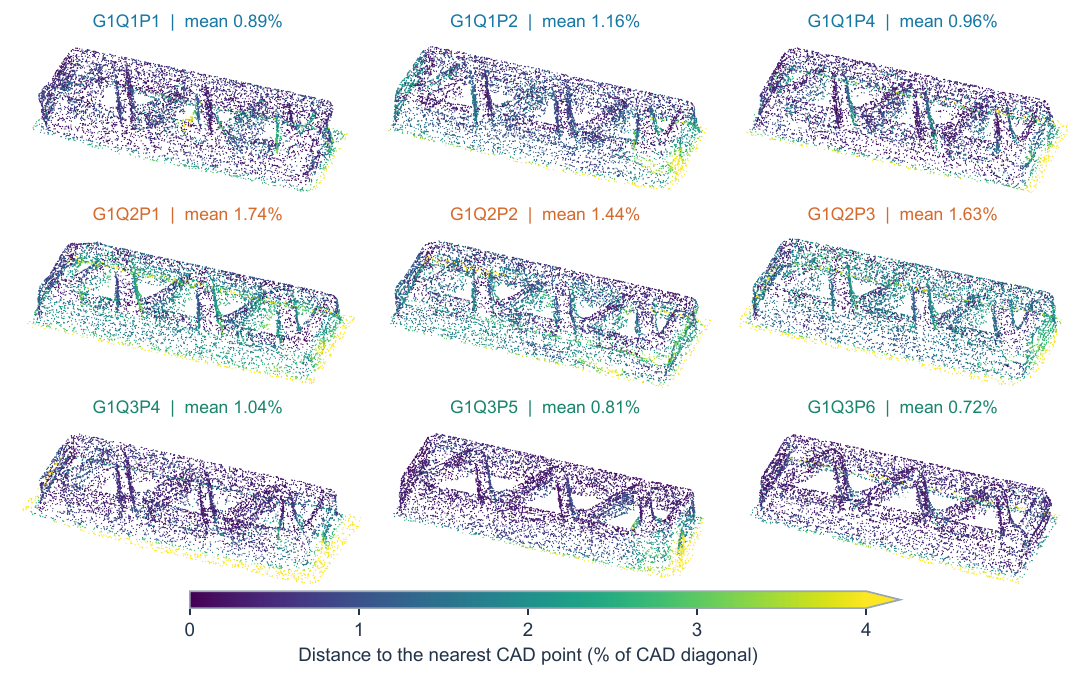}
\caption{Distance maps for all nine G1 specimens, arranged by Q group. All panels use the same view, spatial scale, and colour range and display 9,000 sampled points per specimen. Means use full clouds; values above the 4\% colour limit remain in all summaries.}
\label{fig:atlas}
\end{figure}

Figure~\ref{fig:atlas} maps all nine specimens using the same view and colour scale. The maps show whether larger distances are concentrated in a small region or spread across the component.

\subsection{Larger deviations within individual specimens}
\begin{figure}[!htb]
\centering
\includegraphics[width=.84\linewidth]{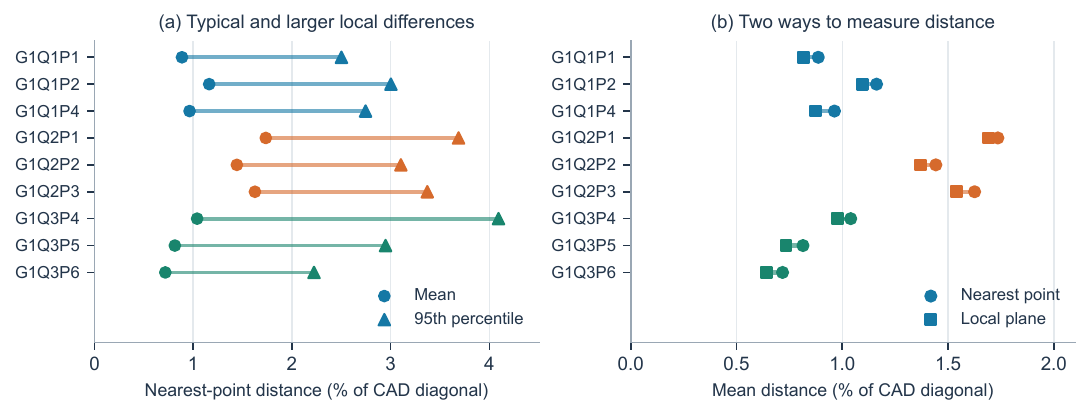}
\caption{Specimen distances (\% CAD diagonal): (a) mean and 95th percentile; (b) nearest-point and local-plane means. Segments join summaries of the same specimen. Plane distances are smaller by definition, not necessarily more accurate.}
\label{fig:specimens}
\end{figure}

Figure~\ref{fig:specimens} compares each specimen's mean with its 95th percentile. G1Q3P4 has a mean of $1.040\%$ of the CAD diagonal and a 95th percentile of $4.092\%$. Its small mean therefore coexists with much larger local distances. Q3 has the lowest group mean, whereas Q1 has the lowest group-average 95th percentile.

\begin{figure}[!htb]
\centering
\includegraphics[width=.95\linewidth]{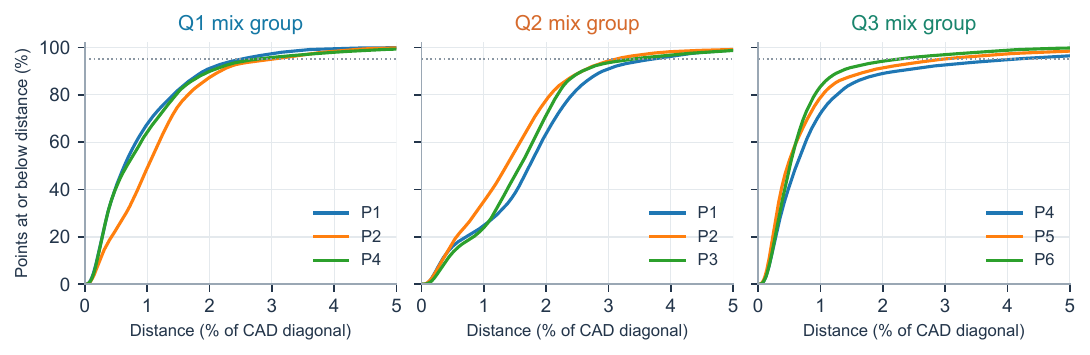}
\caption{Distance distributions using all observed points. P identifies specimens within Q groups; dotted lines mark 95\%. Values beyond the displayed 0--5\% range remain in calculations. No acceptance tolerance is assumed.}
\label{fig:cdf}
\end{figure}

Figure~\ref{fig:cdf} plots the percentage of observed points within each distance. The intersection with the dotted 95\% line gives the 95th percentile. No acceptance tolerance is assumed.

Q2 also has the largest mean normal angle, $32.97^\circ$.

\subsection{Effect of fewer CAD points}
\begin{figure}[!htb]
\begin{minipage}[t]{.58\linewidth}\vspace{0pt}
\centering
\includegraphics[width=\linewidth]{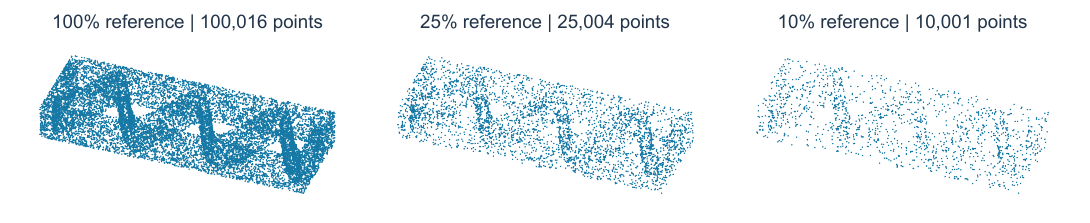}
\caption{CAD sampling (100\%, 25\%, 10\%; seed 17). All panels use a common display mask of 15,000 points and the same view and marker size. Labels give the number of CAD points used in the distance calculations.}
\label{fig:reference}
\end{minipage}
\hfill
\begin{minipage}[t]{.38\linewidth}\vspace{0pt}
\centering
\includegraphics[width=\linewidth]{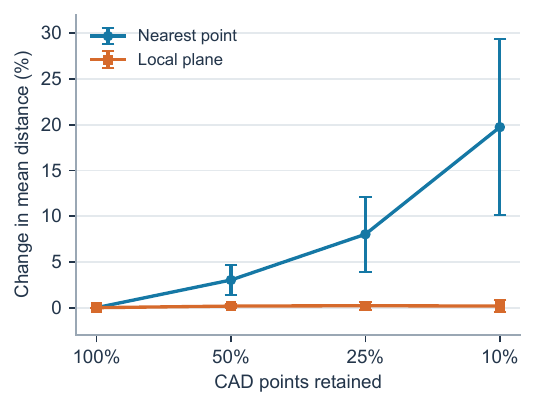}
\caption{Relative score changes at fixed specimen geometry. Means and sample SDs describe nine specimens after averaging three seeds. The full reference defines zero; retained CAD normals are unchanged.}
\label{fig:sampling}
\end{minipage}
\end{figure}

Figure~\ref{fig:reference} shows three CAD sampling levels. The specimen clouds remain fixed. Retaining 50\%, 25\%, and 10\% of CAD points increases the mean nearest-point distance by 3.03\%, 8.03\%, and 19.74\%, respectively (Table~\ref{tab:sampling} and Fig.~\ref{fig:sampling}). These percentages describe increases relative to the full-reference mean; their denominator is not the CAD diagonal.

At 10\% retention, the CAD cloud contains 10,001 points instead of 100,016. The relative increase ranges from 7.58\% to 35.03\% across specimen--seed combinations. Since the specimen points and alignment are unchanged, this increase comes from reference sampling, not a change in the concrete.

The point-to-plane mean increases by only 0.17\% to 0.21\% across the three reduced sampling levels. This is consistent with Eq.~\eqref{eq:decomposition}: the measure excludes offset along the plane. The result applies to this CAD reference and its surface normals. Sensitivity may differ with other normal estimates or more curved geometries.

\begin{table}[!htb]
\setlength{\belowcaptionskip}{3pt}
\caption{Change in mean distance relative to the full reference (\%). Mean $\pm$ SD across nine specimens after averaging seeds.}
\label{tab:sampling}
\centering\small
\begin{tabular}{@{}lrr@{}}
\toprule
CAD points retained & Nearest point & Local plane \\
\midrule
50\% & $3.03\pm1.59$ & $0.17\pm0.24$ \\
25\% & $8.03\pm4.10$ & $0.21\pm0.42$ \\
10\% & $19.74\pm9.60$ & $0.17\pm0.62$ \\
\bottomrule
\end{tabular}
\end{table}

\section{Discussion}
\subsection{Interpreting geometric deviations}
The combination of means, percentiles, and maps distinguishes overall agreement from larger local deviations. Q3 has the lowest group mean, yet G1Q3P4 has a pronounced upper tail. These outputs guide closer inspection without assigning physical acceptance thresholds.

Using the deviation maps to assess mechanical performance would require information on curing, loads, and imperfections in the structural model~\cite{suiker2018walls}. Material identification also requires observations such as strains~\cite{du2025hyper} or, for history-dependent models, stress--strain histories~\cite{guo2025hano}.

Sampling changes alter distances even when specimens are fixed. A shared reference prevents this effect from confounding comparisons. Local-plane distances vary less, but neither measure has been checked against independent dimensional measurements. Comparison with a CAD triangle mesh would test the plane approximation.

\subsection{Limitations}
Nine specimens of one geometry and one campaign cannot establish mix-ingredient effects; recipes and independence of repetitions remain unverified. Reconstruction, scale, and alignment affect distances. Scaling during alignment may remove size differences, dense regions receive greater weight, and hidden surfaces and gaps remain unmeasured. The dataset lacks repeated scans, independent dimensional measurements, and verified defect labels. Thus the study establishes neither physical tolerances nor defect-detection accuracy. A suitable forward model would be needed to use the measured geometry in solver-supervised inverse design, as illustrated by work on wave propagation~\cite{du2026jaxwave}. Other thesis analyses of curvature, image defects, and segmentation are outside this paper.

\section{Conclusion}
We presented a workflow linking overall geometric assessment to local deviations in 3D-printed concrete. Across nine specimens, smaller average distances did not always indicate closer agreement throughout a component. Distance distributions and spatial maps exposed this distinction, with normal angles adding orientation information. Together, these outputs support specimen comparison and identify regions for closer inspection.

The sampling sensitivity analysis reinforces the need for a consistent CAD reference. The workflow guides interpretation of reconstructed geometry; independent dimensional measurements are needed before applying physical acceptance tolerances.

\bibliographystyle{spiebib}
\bibliography{references}
\end{document}